\documentclass[10pt,twocolumn,letterpaper]{article}

\usepackage[pagenumbers]{cvpr}

\usepackage{algorithm}
\usepackage{algpseudocode}

\definecolor{cvprblue}{rgb}{0.21,0.49,0.74}
\usepackage[pagebackref,breaklinks,colorlinks,allcolors=cvprblue]{hyperref}
\usepackage{xcolor}
\usepackage{colortbl}
\newcommand{\cmtt}[1]{{\fontfamily{cmtt}\selectfont #1}}
\definecolor{mainmetric}{gray}{0.9}
\newcolumntype{M}{>{\columncolor{mainmetric}}c}%
\newcommand{\ours}{DriveRSI}

\usepackage{caption}%
\makeatletter
\renewcommand{\cvprsection}{%
  \@startsection{section}{1}{\z@}%
  {-3pt plus -1pt minus -1pt}%
  {3pt plus 1pt minus 1pt}%
  {\large\bf}%
}
\renewcommand{\cvprsubsection}{%
  \@startsection{subsection}{2}{\z@}%
  {-3pt plus -1pt minus -1pt}%
  {3pt plus 1pt minus 1pt}%
  {\elvbf}%
}
\renewcommand{\cvprsubsubsection}{%
  \@startsection{subsubsection}{3}{\z@}%
  {-3pt plus -1pt minus -1pt}%
  {3pt plus 1pt minus 1pt}%
  {\tenbf}%
}
\makeatother

\def\confName{CVPR}
\def\confYear{2027}

\title{\ours{}: Recursive Self-Improvement of World Action Models for\\End-to-end Autonomous Driving}

\author{
Zhenjie Yang$^{2*}$\quad
Xinqi Wang$^{1*}$\quad
Haochen Tian$^{2}$\quad
Caojun Wang$^{2}$\quad
Shaofeng Zhang$^{3}$\quad
Xiaosong Jia$^{1\dagger}$\\[4pt]
$^{1}$Fudan University\quad
$^{2}$The University of Hong Kong\quad
$^{3}$University of Science and Technology of China\\[2pt]
{\small $^*$Equal contribution\quad $^\dagger$Corresponding author}\\[2pt]
{\tt\small yangzj@hku.hk, wangxinqi25@m.fudan.edu.cn, jiaxiaosong@fudan.edu.cn}\\[2pt]
{\small Project page: \url{https://driversi.github.io/}}
}

\begin{document}
\maketitle

\begin{abstract}

World action models (WAMs) generate ego trajectories together with future scene dynamics, enabling them to anticipate the consequences of driving decisions. However, existing WAMs do not use their imagination for self-improvement: it serves only action generation, and post-training in driving relies on external rewards derived from hand-designed rules or separate simulators. Inspired by recursive self-improvement (RSI) in LLM-based agents, we present \textbf{\ours{}}, an RSI framework built around a single WAM with a mixture-of-transformers (MoT) architecture. The WAM uses role-specific transformer weights and a joint attention for three roles: a policy that proposes candidate trajectories, a simulator that imagines the future associated with each trajectory, and an evaluator that assesses each candidate together with its imagined future. \ours{} improves itself iteratively through a \textbf{failure-set-driven} two-step process: \textbf{Failure Mining} and \textbf{Joint Post-Training}. Specifically, it first probes the model on the training scenes and collects those on which it still fails, and then post-trains the policy on these scenes with Group Relative Policy Optimization (GRPO), while the evaluator is trained jointly with the policy on the same candidates and corresponding imagined futures. Each round re-selects the failure sets, increases the exploration strength and refines the evaluator, so that the model also improves its own improvement process. With a single trajectory and no video generation at inference time, \ours{} achieves state-of-the-art (SOTA) results on four benchmarks: NAVSIM navtest with 92.1 PDMS (v1) and 91.8 EPDMS (v2), navhard with 40.1 two-stage EPDMS, and HUGSIM with a zero-shot closed-loop HD-Score of 45.1.

\end{abstract}

\vspace{-15pt}
\section{Introduction}
\label{sec:intro}

\begin{figure*}[t]
  \centering
  \includegraphics[width=\textwidth]{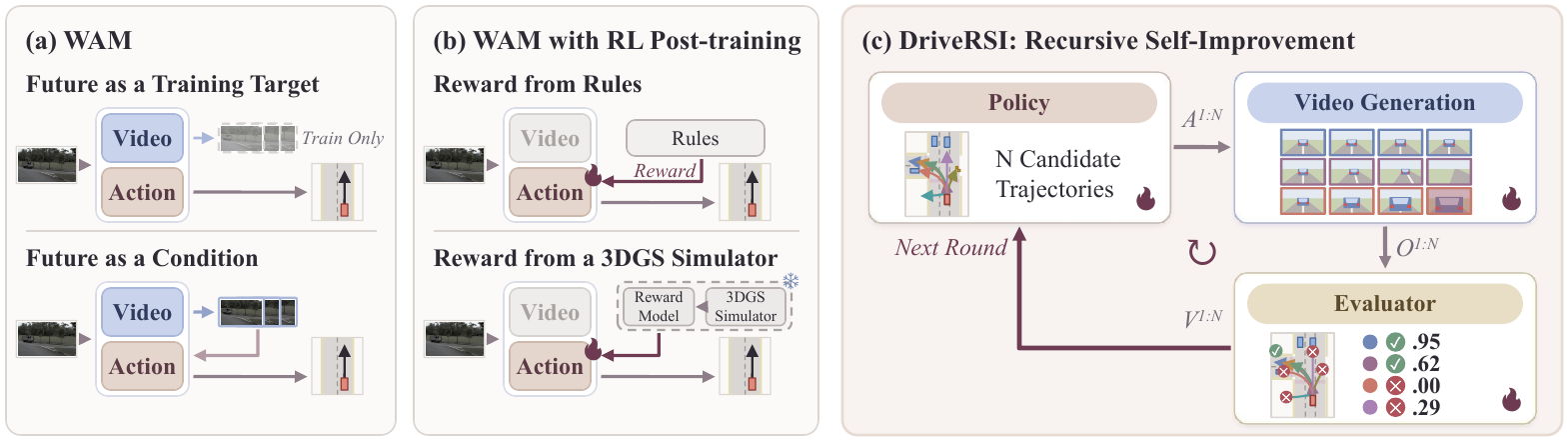}
  \caption{\textbf{Comparison of Imagination Usage in Driving World Action Models.}
  (a) Existing WAMs use the imagined future as a training target or as a condition for the action.
  (b) RL post-training relies on hand-designed rewards or external simulators.
  (c) \textbf{\ours{}} closes the loop inside one WAM: the evaluator assesses the policy's candidates with their imagined futures, which guides policy optimization, scene selection and evaluator refinement.}
  \label{fig:paradigm}
\vspace{-20pt}
\end{figure*}

World action models (WAMs) are rapidly advancing end-to-end autonomous driving~\cite{driveva,drivelaw,drivewam,eponav2,simwam,metis,universe,physwam}. Compared with traditional end-to-end planners~\cite{transfuser,uniad,vad,diffusiondrive,yang2026drivemoe}, WAMs generate the ego trajectory together with the future of the scene: they learn how the world evolves conditioned on the intentions of traffic participants and inherit the priors of video generators pretrained at scale. This ability to anticipate future scene dynamics provides a foundation for self-improvement, enabling WAMs to evaluate the consequences of their own decisions and learn from them.

However, as shown in Fig.~\ref{fig:paradigm}, existing WAMs suffer two limitations that hinder their self-improvement. First,
their imagination serves only action generation: the imagined future is either a training target that is discarded at inference~\cite{fastwam,metis,universe,simwam} or a condition from which the
action is derived~\cite{driveva,drivewam,drivelaw}. Second, post-training in driving relies on
external evaluators that remain fixed during post-training: reinforcement learning (RL) rewards the
policy with hand-designed rules~\cite{simwam,eponav2} or with rewards from a separate simulator,
such as a 3DGS reconstruction~\cite{rad,worldengine} or a generative world
model~\cite{roxdrive,adr1}, and the training scenes are selected by a fixed rule~\cite{simwam}.
As the policy improves, neither the evaluator nor the training scene selection adapts, while the WAM's own video generation capability remains underutilized. Thus, existing WAMs use imagination to generate actions, but not to guide their own improvement. Further discussion of Related Work is provided in App.~\ref{sec:related}.

Meanwhile, recent advances in large language model (LLM)-based agents have demonstrated the potential for self-improvement: these agents generate their own training data, evaluate their outputs, and learn from the resulting feedback, through
self-rewarding~\cite{selfreward}, self-play~\cite{spin,absolutezero}, reinforcement learning on self-generated reasoning~\cite{deepseekr1} and self-improving code~\cite{stop}. This paradigm can be extended to \textbf{\textit{recursive self-improvement (RSI)}}, where a system not only improves its performance but also refines its own improvement process~\cite{rsisurvey}. Recent work has begun to explore RSI in the physical world~\cite{physicalrsi,whoimprovesrobot}, yet its application to autonomous driving remains largely unexplored.

\begin{figure*}[t]
  \centering
  \includegraphics[width=\textwidth]{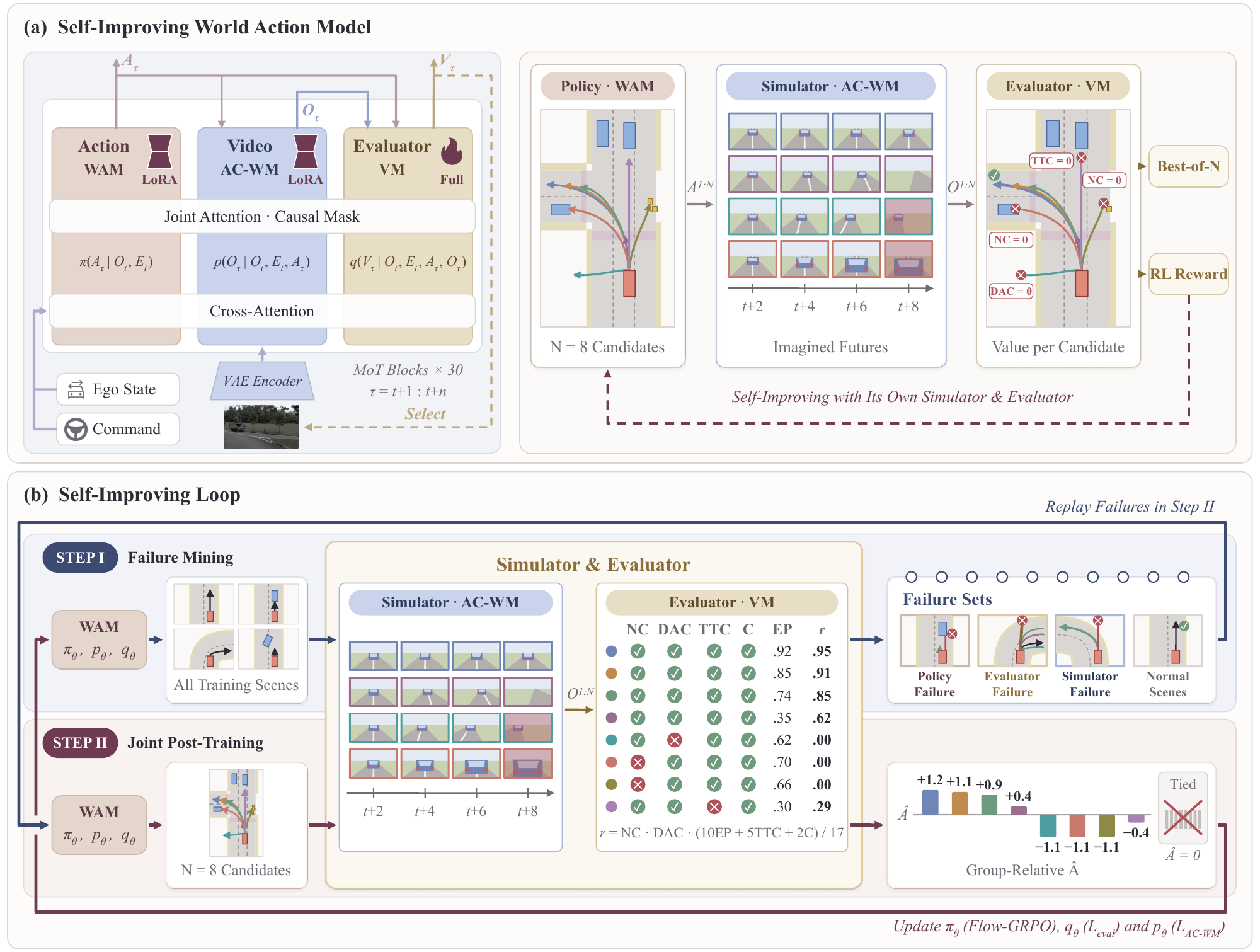}
  \caption{\textbf{Overview of \ours{}}.
   (a) The policy, the simulator and the evaluator share a causally masked joint attention.
  (b) Step~I (Failure Mining) probes the training scenes and selects the failure sets of the three roles; Step~II (Joint Post-Training) samples candidates for each scene, imagines their futures, and post-trains the policy with Flow-GRPO and the evaluator on the same candidates.}
  \label{fig:framework}
\vspace{-10pt}
\end{figure*}

To this end, we propose \textbf{\ours{}}, a recursive self-improvement framework that unifies the policy, simulator, and evaluator within a single WAM using a mixture-of-transformers (MoT) architecture~\cite{mot} (Fig.~\ref{fig:framework}). These three have their own transformer weights and perform distinct functions: the policy generates candidate trajectories, the simulator imagines the future of each trajectory, and the evaluator assesses each candidate together with its imagined future. Through joint attention at every layer, the evaluator can distinguish subtle differences in the outcomes of candidate trajectories, enabling the policy to benefit from imagination without generating video at inference.

\ours{} iteratively improves itself through a \textbf{failure-set-driven} two-step process: \textbf{Failure Mining} and \textbf{Joint Post-Training}. In the first step, the model probes the training scenes and collects those on which it still fails into failure sets. In the second step, the policy is optimized on these failure sets using Group Relative Policy Optimization (GRPO)~\cite{grpo,flowgrpo}, with a positive advantage kept only when the evaluator agrees. Meanwhile, the evaluator is jointly trained on the same candidate trajectories and their imagined futures, while the simulator is kept fixed, which performs best (Sec.~\ref{sec:exp_ablation}). In each round, the updated model re-mines failure sets, increases exploration strength, and refines the evaluator, forming a recursive loop in which the improvement process itself evolves. Without video generation at inference, \ours{} achieves state-of-the-art performance across four evaluation settings on NAVSIM navtest, navhard, and HUGSIM. Our contributions are as follows:
\begin{itemize}[noitemsep,topsep=0pt,leftmargin=*,itemsep=2pt]
    \item We propose \textbf{\ours{}}, the first RSI framework for driving WAMs, unifying the policy, simulator, and evaluator within a single MoT architecture.
    \item We introduce a failure-set-driven RSI loop with \textbf{Failure Mining} and \textbf{Joint Post-Training}, enabling all three roles to improve together.
    \item \ours{} achieves state-of-the-art (SOTA) performance across four benchmarks: NAVSIM navtest with PDMS (v1) and EPDMS (v2), the two-stage navhard benchmark, and zero-shot closed-loop driving on HUGSIM.
    \item We further scale up training data with synthetic scenes from SimScale~\cite{simscale}, achieving consistent gains across all benchmarks using the same RSI loop.
\end{itemize}

\section{Method}
\label{sec:method}
As shown in Fig.~\ref{fig:framework}, \ours{} consists of a self-improving world action model that generates candidate trajectories, imagines their futures, and evaluates their outcomes (Sec.~\ref{sec:model}), and a recursive self-improvement loop comprising Failure Mining and Joint Post-Training (Sec.~\ref{sec:rsi}).

\subsection{Self-Improving World Action Model}
\label{sec:model}

\noindent\textbf{Unified Policy, Simulator and Evaluator.}
\ours{} unifies a policy, a simulator and an evaluator in one model with parameters $\theta$:
\begin{align}
  \text{Policy:}\quad    & \pi_\theta(A_\tau\mid O_t,E_t), \nonumber\\
  \text{Simulator:}\quad & p_\theta(O_\tau\mid O_t,E_t,A_\tau), \label{eq:roles}\\
  \text{Evaluator:}\quad & q_\theta(V_\tau\mid O_t,E_t,A_\tau,O_\tau), \nonumber \\
  \tau &= \{t+1, \ldots, t+n\}, \nonumber
\end{align}
where $t$ is the current time step; $O_t$ and $E_t$ denote the observations and ego information, respectively; and $A_\tau$, $O_\tau$, and $V_\tau$ denote the future trajectory, imagined future (camera latents), and trajectory value estimates, respectively. \ours{} adopts a mixture-of-transformers (MoT) architecture~\cite{mot}, where the three roles have their own Transformer weights and share a VAE encoder~\cite{wan}. Joint attention operates over current-frame latents $O_t$, future trajectory $A$, future-frame latents $O_\tau$, and value tokens $V$, with a causal attention mask controlling information flow between them.  Actions and future video are generated via flow matching~\cite{flowmatching} (See App.~\ref{app:model}).

\begin{figure}[t]
  \centering
  \includegraphics[width=0.66\linewidth]{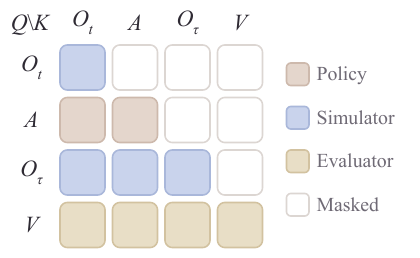}
  \caption{Causal mask of the joint attention (rows: queries; columns: keys; colours: the query's role).}
  \label{fig:mask}
\end{figure}

\noindent
\textbf{Causal Attention Mask.}
The causal attention mask (Fig.~\ref{fig:mask}) has three key properties.
(i)~\textbf{\emph{Actions do not attend to the future}}: the policy requires no imagined future, and single-trajectory inference generates no video.
(ii)~\textbf{\emph{The future attends to the action}}: the simulator is action-conditioned and predicts the future that each trajectory leads to.
(iii)~\textbf{\emph{Value tokens attend to all tokens}}: in every layer, the evaluator attends to the action and video tokens and evaluates a trajectory together with the future it leads to. Since no other tokens attend to the value tokens, neither single-trajectory inference nor imagination computes them.

\noindent
\textbf{Best-of-$N$ Selection and RL Reward.}
The trajectory value $V_\tau$ serves two purposes. At inference time, we sample $N$ candidates, imagine the future of each, and select the one with the highest value.
During post-training, the evaluator predicts a value for each candidate trajectory. This predicted value, together with a base value computed from the training scene, determines which candidate trajectories the policy learns from (Sec.~\ref{sec:rsi}).

\subsection{Self-Improving Loop}
\label{sec:rsi}
As shown in Alg.~\ref{alg:rsi}, \ours{} undergoes iterative self-improvement. In \textbf{Step~I (Failure Mining)}, the current model is probed on all training scenes, and the scenes on which it still fails are collected into the failure sets of the three roles; in \textbf{Step~II (Joint Post-Training)}, the model is post-trained on them. Every round re-selects the failure sets from the model's new failures, raises the exploration strength $\eta$ so that its candidates continue to expose them, and refines the evaluator.

\begin{algorithm}[!htb]
  \caption{Recursive self-improvement in \ours{}.}
  \label{alg:rsi}
  \small
  \begin{algorithmic}[1]
    \Require pre-trained WAM $\theta$; training scenes $\mathcal D$; rounds $R$
    \State $\mathcal N_0\gets\{s\in\mathcal D:\mathrm{PDMS}(A_s^{\mathrm{human}})-\mathrm{PDMS}(A_s^{(0)})>0.1\}$
    \State $\theta\gets\textsc{PostTrain}(\theta,\mathcal N_0)$ \Comment{round 0}
    \For{$r=1,\dots,R$}
      \State $\mathcal P_r\gets\textsc{Probe}(\theta,\mathcal D)$ \Comment{Step I: Failure Mining}
      \State $\mathcal N_r\gets\mathcal N_r^{\mathrm{pol}}\cup\mathcal N_r^{\mathrm{eval}}\cup\mathcal N^{\mathrm{sim}}$
      \State $\theta\gets\textsc{PostTrain}(\theta,\mathcal N_r)$ \Comment{Step II: Joint Post-Training}
    \EndFor
    \State \Return $\theta$
  \end{algorithmic}
\end{algorithm}

\subsubsection*{Step I: Failure Mining}

\noindent\textbf{Policy Failure Sets.}
The current policy outputs $N$ candidates for every training scene: the first candidate, $A^{(0)}$, is the
deterministic Euler output and the other $N-1$ come from the SDE sampler of Step~II. A
candidate is unsafe if it collides, leaves the drivable area or violates TTC:
\begin{gather}
  u_i=\mathbb{I}\big[m_{\mathrm{NC}}<1\ \vee\ m_{\mathrm{DAC}}<1\ \vee\ m_{\mathrm{TTC}}=0\big],\nonumber\\
  \mathcal N_r^{\mathrm{pol}}=\Big\{s\in\mathcal D:\ 0<\textstyle\sum_{i=0}^{N-1}u_i(s)<N\Big\}.
\end{gather}
These mixed groups yield group-relative gradients and mark the frontier of the policy's competence.

\noindent\textbf{Evaluator and Simulator Failure Sets.}
The same probe also reveals the failures of the evaluator, \ie, the scenes in which the candidate it selects scores below the deterministic output,
\begin{gather}
  \mathcal N_r^{\mathrm{eval}}=\big\{s\in\mathcal D:\ \mathrm{PDMS}(A^{(i^\star)})<\mathrm{PDMS}(A^{(0)})\big\},\nonumber\\
  i^\star=\arg\max_i\ U\big(A^{(i)},\hat O^{(i)}\big).
\end{gather}
Since only the logged trajectory of a scene has a real future, the simulator failure set collects the scenes in which the logged trajectory scores higher than the policy's deterministic output, with the logged future as the simulator's target:
\begin{equation}
  \mathcal N^{\mathrm{sim}}=\big\{s\in\mathcal D:\ \mathrm{PDMS}(A_s^{\mathrm{human}})-\mathrm{PDMS}(A_s^{(0)})>0.02\big\}.
\end{equation}

\begin{figure}[t]
  \centering
  \includegraphics[width=\linewidth]{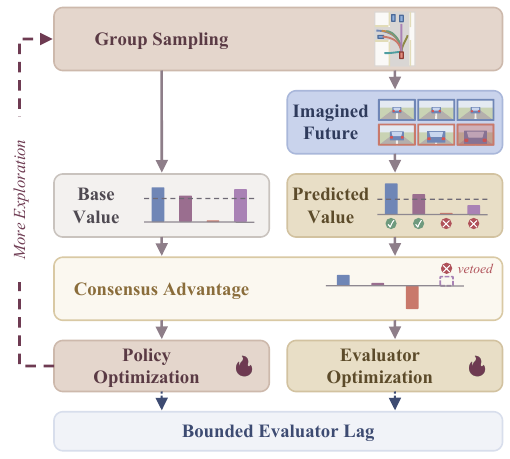}
  \caption{Joint Post-Training (Step~II) on one training scene.}
  \label{fig:step2}
\vspace{-15pt}
\end{figure}

\subsubsection*{Step II: Joint Post-Training}

\noindent\textbf{Group Sampling.}
For each scene (Fig.~\ref{fig:step2}) we sample a group of $N$ candidates that share the initial noise and differ
only in the late denoising steps, which are the SDE steps of Flow-GRPO~\cite{flowgrpo} with a noise scale $s_k\propto\eta$ (App.~\ref{app:train}).

\noindent\textbf{Imagined Futures and Predicted Values.}
For each candidate, the simulator imagines its future, and the evaluator estimates its value in the context of the scene and this future:
\begin{equation}
  \begin{gathered}
  \hat O_i\sim p_\theta(O_\tau\mid O_t,E_t,A_i),\\
  \hat r_i=r\big(q_\theta(V_\tau\mid O_t,E_t,A_i,\hat O_i)\big),
  \end{gathered}
\end{equation}
where $\hat r_i$ is its predicted value and $r$ is a training reward that aggregates the driving metrics
(App.~\ref{app:train}); its base value $r_i$ is the same reward on the driving metrics measured in the training scene.

\noindent\textbf{Consensus Advantage.}
The consensus advantage combines both values: a positive advantage is retained only if the predicted value also exceeds its group mean:
\begin{equation}
  \begin{gathered}
  \hat A_i=\frac{r_i-\mathrm{mean}_j\,r_j}{\mathrm{std}_j\,r_j+\delta},\\
  \tilde A_i=
  \begin{cases}
    0, & \hat A_i>0,\ \mathrm{std}_j\,\hat r_j>\delta,\ \hat r_i\le\mathrm{mean}_j\,\hat r_j,\\
    \hat A_i, & \text{otherwise,}
  \end{cases}
  \end{gathered}
  \label{eq:consensus}
\end{equation}
where $\hat A_i$ is the group-relative advantage of GRPO~\cite{grpo,flowgrpo} computed from the base values. Only groups with $\mathrm{std}_j\,r_j>\delta$ contribute to the policy gradient: the tie threshold $\delta$ keeps standardization from inflating negligible reward differences between near-identical candidates (App.~\ref{app:train}). Used as the sole reward, the evaluator would be exploited by the policy (Sec.~\ref{sec:exp_ablation}); in the consensus, it can only withdraw reinforcement, which limits the exploitation of its errors.

\noindent\textbf{Model Optimization.}
For the policy, only its LoRA adapter~\cite{lora} is trained, with the clipped Flow-GRPO objective on $\tilde A_i$ and an anchor of weight $\beta$ (Eq.~\eqref{eq:objective} in App.~\ref{app:train}). The anchor is tied to the exploration strength:
\begin{equation}
  \nabla_\mu\log\mathcal N\big(x_{k+1};\mu,s_k^2I\big)=\frac{\xi_k}{s_k}\ \propto\ \frac1\eta,
\end{equation}
so $\beta\eta$ is kept fixed. As the policy improves, fewer scenes have mixed candidates; each round therefore raises $\eta$ until the probe again exposes enough failures.

For the simulator, its LoRA adapter learns the real future conditioned on the logged action, with the action-conditioned world-model loss of pre-training (App.~\ref{app:model}).

For the evaluator, it is fully trained to predict the driving metrics $y_m(A)$ of each candidate, such as collision and drivable-area compliance, from the candidate and its imagined future,
\begin{equation}
  \mathcal L_{\mathrm{eval}}=\mathbb E_{(A,\hat O)\sim\mathcal C}
  \sum_{m\in\mathcal M}\mathrm{BCE}\big(p_m(A,\hat O),\,y_m(A)\big),
  \label{eq:eval}
\end{equation}
where $\mathcal C$ is the set of the policy's candidates with their imagined futures in the rollout.

\noindent\textbf{Bounded Evaluator Lag.}
Since the policy reuses each rollout for $K$ clipped updates while the evaluator is trained on it once, the evaluator lags behind the policy, and the anchor bounds this lag. For any per-candidate error $e\in[0,1]$ of the evaluator, with $\nu_\theta$ the distribution of the candidates and their imagined futures under the policy $\theta$ and $\theta'$ the policy whose candidates the evaluator was trained on (App.~\ref{app:train}),
\begin{multline}
  \big|\mathbb E_{\nu_\theta}e-\mathbb E_{\nu_{\theta'}}e\big|\\
  \le\frac12\Big(\kappa_0+\sum_k\frac{\mathbb E\,\|\mu_\theta(x_k)-\mu_{\theta'}(x_k)\|^2}{s_k^2}\Big)^{1/2},
  \label{eq:lag}
\end{multline}
where $\kappa_0$ accounts for the deterministic steps. Resetting the anchor in each round keeps the lag from accumulating.

\section{Experiments}
\label{sec:exp}

\subsection{Experimental Setup}
\label{sec:exp_setup}

\noindent\textbf{Benchmarks.}
On NAVSIM~\cite{navsim,navsimv2}, we train on navtrain (103,288 scenes) and test on
navtest (12,146 scenes), reporting PDMS (v1) and EPDMS (v2); we also report the two-stage
EPDMS on navhard. On HUGSIM~\cite{hugsim}, we evaluate closed-loop driving zero-shot on
the prechallenge345 scenes, reporting the HD-Score and route completion overall and per
difficulty level, in the \textit{before\_fixes} setting used by DrivoR~\cite{drivor}
with the ground-truth navigation commands provided by HUGSIM; we
evaluate the NAVSIM checkpoint trained with SimScale data directly, without any training on HUGSIM.
Following DrivoR~\cite{drivor}, the final model is also trained on the planner-based synthetic scenes of SimScale~\cite{simscale}, which are generated from navtrain logs and share no log
with navtest or navhard; they are probed in the same way and mixed into the failure sets.
The tables also list the model trained on navtrain alone.

\noindent\textbf{Implementation Details.}
The model takes the front-view camera image as its observation and outputs a 4\,s trajectory of
eight waypoints at 2\,Hz, each given as $(\Delta x,\Delta y,\Delta\psi)$; the simulator imagines
the VAE latents of the front camera at four future time steps, and the evaluator predicts the six
NAVSIM sub-scores $\mathcal M=\{\mathrm{NC},\mathrm{DAC},\mathrm{TTC},\mathrm{EP},\mathrm{DDC},\mathrm C\}$,
with one head per sub-score after the 30 blocks. The simulator, the policy and the evaluator have
7.18B, 1.76B and 0.82B parameters. The simulator's weights are initialized from a Wan2.2-TI2V-5B~\cite{wan} video model fine-tuned on
NAVSIM~\cite{drivewam}, and the narrower weights of the policy and the evaluator are
initialized from its blocks, so that all three roles share one attention space from the start. Pre-training mixes the three
roles, first on logged trajectories and futures and then on the model's own actions and
imagined futures; the evaluator is thus trained almost exclusively on a single future per scene and tends to be optimistic. Single-trajectory inference uses 10 Euler steps of the policy, and PDMS is computed with the official NAVSIM toolkit.

\noindent\textbf{Post-training Details.}
Post-training runs the self-improvement loop: a first round trains on the scenes in which the logged trajectory clearly outperforms the policy, two rounds re-select the failure set from the model's own failures, two joint rounds train the policy and the evaluator together, with exploration increasing as the policy improves, and a final round adds the SimScale scenes (App.~\ref{app:model} and~\ref{app:train}). In every round, $N=8$ candidates are sampled per scene, each rollout is reused for $K=4$ clipped updates, the tie threshold is $\delta=0.02$, and the ego-progress weight of the training reward is $w=10$. Across rounds, $\eta$ rises from 0.3 to 0.5 and 0.7 with $\beta\eta=30$; a round ends when further training on its failure sets no longer improves PDMS.

\subsection{Main Results}
\label{sec:exp_sota}

\begin{table}[t]
  \centering
    \caption{\textbf{Performance on the NAVSIM \cmtt{navtest} (v1) Leaderboard}. $^\ddagger$~denotes methods that use multiple candidates at test time. $^\S$~SimWAM uses per-axis anchor weights; with uniform weights, as used by \ours{}, it reaches 91.6 PDMS~\cite{simwam}.}
  \label{tab:navtest}
  \footnotesize
  \setlength{\tabcolsep}{1.75pt}
  \newcommand{\tnote}[1]{{\scriptsize(#1)}}
  \begin{tabular*}{\columnwidth}{@{\extracolsep{\fill}}lcccccM}
    \toprule
    Method & NC & DAC & TTC & C & EP & \textbf{PDMS} \\
    \midrule
    \multicolumn{6}{@{}l}{\emph{End-to-end planners}} & \\
    UniAD~\cite{uniad} & 97.8 & 91.9 & 92.9 & 100.0 & 78.8 & 83.4 \\
    TransFuser~\cite{transfuser} & 97.7 & 92.8 & 92.8 & 100.0 & 79.2 & 84.0 \\
    DiffusionDrive~\cite{diffusiondrive} & 98.2 & 96.2 & 94.7 & 100.0 & 82.2 & 88.1 \\
    WoTE~\cite{wote} & 98.5 & 96.8 & 94.9 & 99.9 & 81.9 & 88.3 \\
    HAD~\cite{had} & 98.2 & 97.3 & 97.5 & 100.0 & 87.4 & 90.2 \\
    GoalFlow~\cite{goalflow} & 98.4 & 98.3 & 94.6 & 100.0 & 85.0 & 90.3 \\
    Hydra-MDP~\cite{hydramdp} & 98.7 & 98.2 & 95.0 & 100.0 & 86.5 & 91.0 \\
    iPad~\cite{ipad} & 98.6 & 98.3 & 94.9 & 100.0 & 88.0 & 91.7 \\
    \midrule
    \multicolumn{6}{@{}l}{\emph{Vision--language--action models}} & \\
    DriveVLA-W0~\cite{drivevlaw0} & 98.7 & 96.2 & 95.5 & 100.0 & 82.2 & 88.4 \\
    AutoVLA~\cite{autovla} & 98.4 & 95.6 & 98.0 & 99.9 & 81.9 & 89.1 \\
    ReCogDrive~\cite{recogdrive} & 97.9 & 97.3 & 94.9 & 100.0 & 87.3 & 90.8 \\
    ReflectDrive~\cite{reflectdrive} & 97.7 & \textbf{99.3} & 93.5 & 100.0 & 86.9 & 91.1 \\
    DriveFine~\cite{drivefine} & 98.8 & 98.6 & 96.2 & 100.0 & 86.9 & 91.8 \\
    \midrule
    \multicolumn{6}{@{}l}{\emph{World action models}} & \\
    LAW~\cite{law} & 96.4 & 95.4 & 88.7 & 99.9 & 81.7 & 84.6 \\
    World4Drive~\cite{world4drive} & 97.4 & 94.3 & 92.8 & 100.0 & 79.9 & 85.1 \\
    Epona~\cite{epona} & 97.9 & 95.1 & 93.8 & 99.9 & 80.4 & 86.2 \\
    PWM~\cite{pwm} & 98.6 & 95.9 & 95.4 & 100.0 & 81.8 & 88.1 \\
    DreamerAD~\cite{dreamerad} & 98.0 & 97.2 & 94.3 & 100.0 & 83.1 & 88.7 \\
    DriveLaW~\cite{drivelaw} & 99.0 & 97.1 & 96.7 & 100.0 & 81.3 & 89.1 \\
    Metis~\cite{metis} & 98.3 & 97.1 & 94.7 & 100.0 & 83.4 & 89.1 \\
    DAWN~\cite{dawn} & 98.7 & 95.9 & 96.0 & 100.0 & 84.3 & 89.1 \\
    DriveDreamer-Policy~\cite{drivedreamerpolicy} & 98.4 & 97.1 & 95.1 & 100.0 & 83.5 & 89.2 \\
    DriveWAM~\cite{drivewam} & 98.3 & 98.1 & 95.2 & 100.0 & 84.3 & 90.1 \\
    OSWAM~\cite{oswam} & 98.6 & 98.0 & 95.6 & 100.0 & 84.3 & 90.3 \\
    DriveFuture~\cite{drivefuture} & 98.8 & 99.1 & 95.4 & 100.0 & 84.2 & 90.7 \\
    DriveVA~\cite{driveva} & \textbf{99.2} & 97.5 & \textbf{98.7} & 100.0 & 83.5 & 90.9 \\
    UNIVERSE~\cite{universe} & 99.1 & 97.6 & 98.5 & 100.0 & 83.6 & 91.0 \\
    SimVTA~\cite{simvta} & 98.0 & 97.2 & 97.0 & 100.0 & 86.7 & 91.3 \\
    PhysWAM~\cite{physwam} & 99.0 & 97.5 & 98.5 & 99.8 & \textbf{88.7} & 91.4 \\
    SimWAM$^\S$~\cite{simwam} & 98.5 & 99.1 & 96.1 & 99.8 & 86.5 & 91.9 \\
    \multicolumn{1}{@{}l}{\textbf{\ours{}}
    } & 98.6 & 99.2 & 96.1 & 100.0 & 86.1 & 92.0 \\
    \multicolumn{1}{@{}l}
    {\textbf{\ours{}-Scale}}
    & 98.6 & \textbf{99.3} & 96.1 & 100.0 & 86.4 & \textbf{92.1} \\
    \midrule
    \multicolumn{6}{@{}l}{\emph{Multiple candidates at test time}$^\ddagger$} & \\
    Metis~\cite{metis} \tnote{best-of-6} & 98.5 & 97.5 & 95.1 & 100.0 & 84.0 & 89.7 \\
    PhysWAM~\cite{physwam} \tnote{medoid-of-8} & \textbf{99.0} & 97.4 & \textbf{98.6} & 99.9 & \textbf{89.6} & 91.7 \\
    \multicolumn{1}{@{}l}{\textbf{\ours{}} \tnote{%
    best-of-8}} & 98.6 & 99.2 & 95.8 & 100.0 & 86.7 & 92.1 \\
    \multicolumn{1}{@{}l}
    {\textbf{\ours{}-Scale} \tnote{best-of-8}}
    & 98.6 & \textbf{99.4} & 96.1 & 100.0 & 86.6 & \textbf{92.2} \\

    \bottomrule
  \end{tabular*}
\end{table}

\begin{table}[t]
  \centering
  \caption{\textbf{Zero-shot closed-loop driving on HUGSIM} (prechallenge345): HD-Score overall (All) and
  per difficulty level, and route completion (RC).}
  \label{tab:hugsim}
  \footnotesize
  \setlength{\tabcolsep}{2.6pt}
  \begin{tabular}{lMccccc}
    \toprule
    Method & \textbf{All} & Easy & Med. & Hard & Extr. & RC \\
    \midrule
    VAD~\cite{vad} & 13.4 & 36.3 & 9.5 & 8.0 & 11.5 & 31.4 \\
    LTF~\cite{transfuser} & 23.7 & 58.9 & 18.0 & 9.8 & 25.9 & 38.9 \\
    DiffusionDrive-ViRA~\cite{vira} & 28.6 & 69.3 & 20.7 & 12.0 & 12.3 & 43.3 \\
    HAD-L~\cite{had} & 30.8 & 65.9 & 31.4 & 18.0 & 22.5 & 47.5 \\
    UniAD~\cite{uniad} & 32.7 & 64.9 & 45.8 & 20.6 & 6.6 & 45.9 \\
    LTFv7~\cite{ltfv7} & 34.8 & 65.6 & 31.4 & \textbf{26.3} & 16.2 & 46.2 \\
    DrivoR~\cite{drivor} & 35.7 & 73.3 & 34.6 & 18.8 & \textbf{32.5} & 49.8 \\
    Gigapixel~\cite{selfplaydrive} & 38.5 & 67.4 & 51.9 & 19.1 & 21.6 & 50.1 \\
    \midrule
    \textbf{\ours{}} & 38.8 & 82.0 & 54.6 & 19.1 & 10.1 & 50.2 \\
    \textbf{\ours{}-Scale} & \textbf{45.1} & \textbf{87.3} & \textbf{66.4} & 24.8 & 9.4 & \textbf{55.1} \\
    \bottomrule
  \end{tabular}
\end{table}

\begin{table}[t]
  \centering
  \caption{\textbf{Performance on the NAVSIM EPDMS \cmtt{navtest} (v2) and two-stage EPDMS on \cmtt{navhard} (v2) Leaderboard}.}
  \label{tab:epdms}
  \footnotesize
  \setlength{\tabcolsep}{4pt}
  \begin{tabular}{llcc}
    \toprule
    Method & Venue & \cmtt{navtest} & \cmtt{navhard} \\
    \midrule
    LTF~\cite{transfuser} & TPAMI'23 & -- & 25.1 \\
    DiffusionDrive~\cite{diffusiondrive} & CVPR'25 & -- & 27.5 \\
    GTRS-DP~\cite{gtrs} & arXiv'25 & -- & 23.8 \\
    GuideFlow~\cite{guideflow} & CVPR'26 & -- & 27.1 \\
    ReCogDrive~\cite{recogdrive} & ICLR'26 & -- & 25.7 \\
    SGDrive~\cite{sgdrive} & CVPR'26 & -- & 25.5 \\
    Epona~\cite{epona} & ICCV'25 & 85.1 & -- \\
    DriveVLA-W0~\cite{drivevlaw0} & ICLR'26 & 86.1 & -- \\
    Drive-JEPA~\cite{drivejepa} & arXiv'26 & 87.8 & -- \\
    SimVTA~\cite{simvta} & arXiv'26 & 88.2 & -- \\
    HAD-L~\cite{had} & ECCV'26 & 88.5 & 32.3 \\
    DriveLaW~\cite{drivelaw} & CVPR'26 & 88.6 & -- \\
    DriveDreamer-Policy~\cite{drivedreamerpolicy} & NeurIPS'26 & 88.7 & -- \\
    EponaV2~\cite{eponav2} & arXiv'26 & 88.9 & 36.1 \\
    FlowR2A~\cite{flowr2a} & arXiv'26 & 88.9 & -- \\
    Latent-WAM~\cite{latentwam} & MM'26 & 89.3 & -- \\
    Metis~\cite{metis} & arXiv'26 & 89.5 & 32.2 \\
    DVGT-2~\cite{dvgt2} & arXiv'26 & -- & 31.7 \\
    DriveFuture~\cite{drivefuture} & NeurIPS'26 & 89.9 & 34.6 \\
    World4Drive~\cite{world4drive} & ICCV'25 & -- & 34.9 \\
    4D-WAM~\cite{fourdwam} & arXiv'26 & -- & 35.9 \\
    GeoWAM~\cite{geowam} & arXiv'26 & -- & 36.6 \\
    LTFv7~\cite{ltfv7} & ECCV'26 & 90.1 & -- \\
    SimWAM~\cite{simwam} & arXiv'26 & 90.2 & 37.6 \\
    PhysWAM~\cite{physwam} & arXiv'26 & 90.3 & 38.1 \\
    RISE~\cite{rise} & arXiv'26 & 90.8 & -- \\
    VITAL~\cite{vital} & arXiv'26 & 91.1 & 38.6 \\
    \midrule
    \textbf{\ours{}} & Ours & 91.7 & 36.4 \\
    \textbf{\ours{}-Scale} & Ours & \textbf{91.8} & \textbf{40.1} \\
    \bottomrule
  \end{tabular}
\vspace{-10pt}
\end{table}

\noindent\textbf{Results.}
\ours{} reaches 92.2 PDMS on navtest with best-of-8 selection by its evaluator, the
best in Tab.~\ref{tab:navtest}, and 92.1 with a single trajectory, which generates no video;
both surpass all compared world action models, including SimWAM, which also
post-trains its WAM with RL. Trained on navtrain alone and without per-axis anchor weights,
\ours{} exceeds both SimWAM's best setting (91.9) and SimWAM with uniform weights (91.6):
SimWAM modifies the RL objective, whereas \ours{} changes the training scenes and the evaluator. On EPDMS (Tab.~\ref{tab:epdms}), with stricter checks on
traffic rules, lane keeping and comfort, it leads on navtest (91.8) and on the harder
two-stage navhard (40.1). Applied in the same way to the synthetic scenes of SimScale, the loop improves every benchmark score, indicating that self-improvement scales with data. In zero-shot closed loop, \ours{} reaches the highest HD-Score on HUGSIM
(45.1, Tab.~\ref{tab:hugsim}), although it is never trained in closed loop.

\subsection{Effectiveness of Recursive Self-Improvement}
\label{sec:exp_rsi}

\begin{figure}[!htb]
  \centering
  \includegraphics[width=\linewidth]{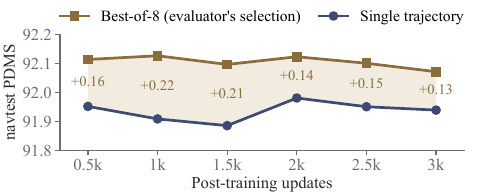}
  \caption{Comparison of best-of-8 selection and the single trajectory (navtest PDMS).}
  \label{fig:bon}
\end{figure}

\begin{table}[t]
  \centering
    \caption{\textbf{NAVSIM \cmtt{navtest} PDMS over the rounds of recursive self-improvement}. Single denotes the single trajectory.}
  \vspace{-5pt}
  \label{tab:ladder}
  \small
  \setlength{\tabcolsep}{4pt}
  \begin{tabular}{llcc}
    \toprule
    Round & Updated roles & Single & Best-of-8 \\
    \midrule
    Pre-trained & -- & 90.3 & 90.4 \\
    Round 0 & policy & 91.0 & 90.7 \\
    Round 1 & evaluator & 91.0 & 91.5 \\
    Round 2 & policy & 91.4 & 91.6 \\
    Joint round 1 & policy, evaluator & 91.7 & 91.7 \\
    Joint round 2 & policy, evaluator & 92.0 & 92.1 \\
    + SimScale data & policy, evaluator & \textbf{92.1} & \textbf{92.2} \\
    \bottomrule
  \end{tabular}
\vspace{-9pt}
\end{table}

Tab.~\ref{tab:ladder} shows that the rounds improve both the policy and the mechanism that improves it. The single trajectory, which involves no selection, improves in every round that trains
the policy, from 90.3 to 92.1, and best-of-8 rises from 90.4 to 92.2. Selection gains the most immediately after the evaluator is trained (+0.5 in round~1); thereafter, the single trajectory gains 1.1 versus 0.7 for best-of-8: post-training transfers much of the selection gain to the single trajectory, and selection still adds 0.13--0.22 PDMS at every checkpoint of a SimScale-round run (Fig.~\ref{fig:bon}). These gains stem from re-mining rather than from additional updates. As the policy learns its failure set, the set's groups become tied and cease to contribute to the policy gradient (Eq.~\eqref{eq:mix}, App.~\ref{app:train}; the tied share grows from 20\% to 48\% within round~2, App.~\ref{app:stats}): continuing round~0 for another 4k updates never exceeds its 91.0 PDMS, whereas 3k updates on a re-mined failure set under identical $\eta$, $\beta$ and $\delta$ raise the single trajectory to 91.2. The policy failure set shrinks from 5,034 to 2,815 scenes and the unsafe deterministic outputs on
training scenes fall from 1,747 to 292 (App.~\ref{app:stats}): a better model leaves fewer failures, so the loop raises the exploration strength $\eta$ to expose enough new ones, and self-improvement continues.

\subsection{Ablation Studies}
\label{sec:exp_ablation}

\begin{figure*}[t]
  \centering
  \includegraphics[width=\textwidth]{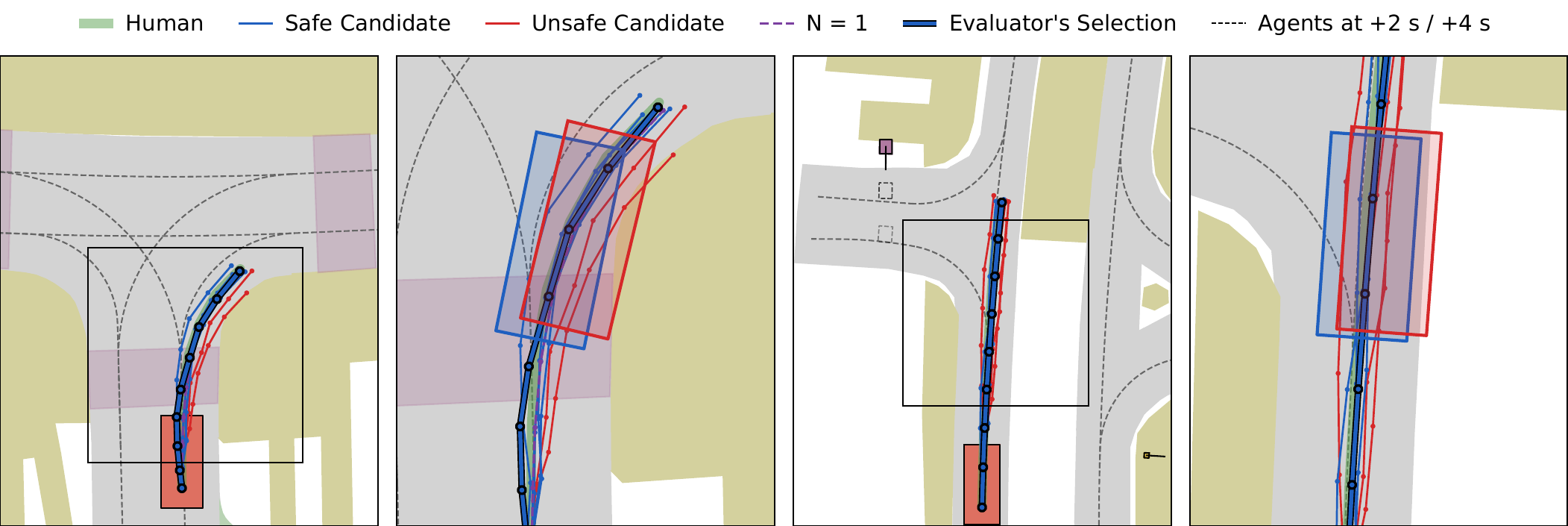}\\[2pt]
  \begin{minipage}[t]{0.5\textwidth}\centering
    {\small (a) Right turn with two corner-cutting candidates.}
  \end{minipage}%
  \begin{minipage}[t]{0.5\textwidth}\centering
    {\small (b) Straight road with four candidates crossing the road edge.}
  \end{minipage}
  \caption{\textbf{Discrimination of near-identical candidates by the evaluator in two navtrain scenes}. Each zoom shows the ego footprints at $t{+}2.5$\,s of the selected candidate (blue) and an unsafe one (red) under the official metrics. The evaluator's DAC probabilities: (a) 0.13 and 0.20 for the corner-cutting candidates, 0.67 for the selected one; (b) 0.16--0.42 for the unsafe candidates, 0.79--0.98 for the safe ones.}
  \label{fig:futures}
\vspace{-15pt}
\end{figure*}

\begin{figure*}[t]
  \centering
  \vspace{4bp}\includegraphics[width=\textwidth,trim=0 0 0 4,clip]{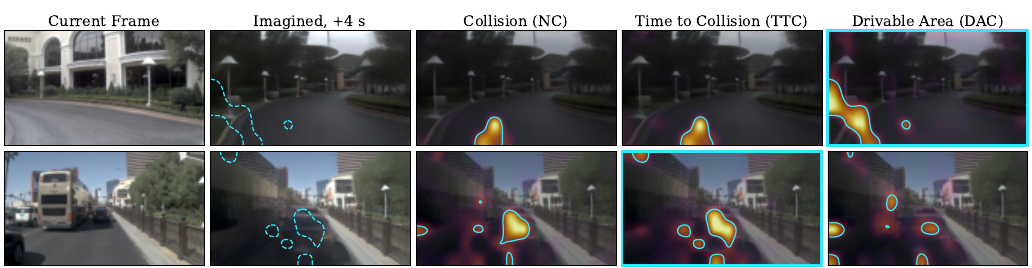}
  \caption{\textbf{Sensitivity of the evaluator's outputs to the imagined future}. Each row shows a candidate and the Grad$\times$Input magnitude of its NC, TTC and DAC logits with respect to the imagined future (each normalized, cyan contours at 60\%); the failed metric is framed in cyan, and its contour is dashed on the imagined frame. Top (leaving the drivable area): DAC is most sensitive to the curb on the left. Bottom (TTC violation): NC and TTC are most sensitive to the lead vehicle, consistent with the definitions of the metrics.}
  \label{fig:saliency}
\vspace{-17pt}
\end{figure*}

\begin{table}[t]
  \centering
  \caption{\textbf{Ablation of the failure sets on NAVSIM \cmtt{navtest}}. Low-score scenes are those in which the pre-trained single trajectory scores below 0.9, and Unsafe denotes the share of safety failures among the sampled scenes.}
  \vspace{-5pt}
  \label{tab:failsets}
  \small
  \setlength{\tabcolsep}{4pt}
  \begin{tabular}{lccc}
    \toprule
    Policy training scenes & Scenes & Unsafe & PDMS \\
    \midrule
    Low-score & 19,369 & 9\% & 90.0 \\
    Low-score + random (1:1) & 103,288 & 5\% & 89.6 \\
    Human gap (round 0) & 1,865 & 94\% & \textbf{91.0} \\
    \bottomrule
  \end{tabular}
\vspace{-5pt}
\end{table}

\noindent\textbf{Failure Sets.}
Training the policy on its own failures outperforms training on low-score scenes (91.0 vs.\ 90.0, Tab.~\ref{tab:failsets}): only 9\% of the low-score scenes are safety failures, and most others score low only in ego progress. With the policy fixed, retraining the evaluator on its own failure set alone does not improve selection, whereas adding the policy failure set yields slightly better selection (Tab.~\ref{tab:evaluator}): the policy's failures also provide training data for the evaluator, which is why the joint rounds train both roles on both failure sets.

\begin{table}[t]
  \centering
  \caption{\textbf{Anchor strength $\beta$ on NAVSIM \cmtt{navtest}}: PDMS of the single trajectory after 1k, 3k and 5k updates, with $\eta=0.1$ and without tie threshold.}
  \vspace{-8pt}
  \label{tab:beta}
  \small
  \setlength{\tabcolsep}{6pt}
  \begin{tabular}{cccc}
    \toprule
    $\beta$ & 1k & 3k & 5k \\
    \midrule
    110 & 88.4 & 88.7 & 88.9 \\
    300 & \textbf{89.8} & \textbf{89.9} & \textbf{90.0} \\
    \bottomrule
  \end{tabular}
\vspace{-10pt}
\end{table}

\begin{table}[t]
  \centering
  \caption{\textbf{Effect of the exploration strength $\eta$}. Oracle@8: PDMS of the best of 8 candidates on NAVSIM \cmtt{navtest}. Mixed scenes: share of navtrain scenes whose candidates are partly unsafe.}
  \vspace{-6pt}
  \label{tab:eta}
  \small
  \setlength{\tabcolsep}{6pt}
  \begin{tabular}{ccc}
    \toprule
    $\eta$ & Oracle@8 & Mixed scenes \\
    \midrule
    0.3 & 93.1 & 2.7\% \\
    0.5 & \textbf{93.8} & \textbf{8.5\%} \\
    \bottomrule
  \end{tabular}
\vspace{-10pt}
\end{table}

\noindent\textbf{Group Sampling and Policy Optimization.}
A naive Flow-GRPO raises ego progress at the expense of safety and lowers PDMS from 90.3 to 83.7 (App.~\ref{sec:exp_loop}). The anchor strength determines whether RL improves the policy: at $\eta=0.1$, raising $\beta$ from 110 to 300 adds 1.1--1.4 PDMS at every checkpoint (Tab.~\ref{tab:beta}); with $\beta=110$ the policy drives 0.8--1.0\,m further in 4\,s than the pre-trained model, with $\beta=300$ only 0.3--0.4\,m. A larger $\eta$ exposes more failures (Tab.~\ref{tab:eta}): the share of training scenes with mixed candidates rises from 2.7\% to 8.5\%, and the best of 8 candidates on navtest from 93.1 to 93.8 PDMS.

\begin{table}[t]
  \centering
    \caption{\textbf{Effect of the evaluator's training data on NAVSIM \cmtt{navtest}}. Top: gain of the selected candidate over the single trajectory on the same 8 candidates. Bottom: best-of-8 PDMS of an evaluator retrained with the policy fixed (initially 92.1).}
  \label{tab:evaluator}
  \small
  \setlength{\tabcolsep}{4pt}
  \resizebox{\columnwidth}{!}{%
  \begin{tabular}{lc}
    \toprule
    Evaluator training data & Gain \\
    \midrule
    Pre-trained: 1 trajectory per scene (human, policy output) & $-$0.3 \\
    8 policy candidates, all scenes & +0.0 \\
    8 policy candidates, half low-score scenes & +0.1 \\
    \textbf{8 policy candidates, probed failures} & \textbf{+0.4} \\
  \end{tabular}}\\
  \begin{tabular*}{\columnwidth}{@{\hspace{\tabcolsep}\extracolsep{\fill}}lccc}
    \midrule
    Evaluator training scenes & 0.5k & 1k & 1.5k \\
    \midrule
    Evaluator failure set & 91.9 & 92.0 & 91.8 \\
    + policy failure set & 92.0 & \textbf{92.2} & 91.9 \\
    \bottomrule
  \end{tabular*}
\end{table}

\noindent\textbf{Imagined Futures and Predicted Values.}
Selection strongly depends on the evaluator's training data (Tab.~\ref{tab:evaluator}): on the same candidates, the gain rises from $-0.3$ to $+0.4$ when the evaluator is trained on the policy's own probed candidates (App.~\ref{app:train}), whereas training on all scenes or on low-score scenes gives at most +0.1. An externally coupled scorer, by contrast, leaves the candidates unexploited: reading the WAM's imagined futures (App.~\ref{app:baseline}), it selects 90.1 PDMS from 32 candidates whose best reaches 98.2, no better than the generator's single trajectory (Tab.~\ref{tab:coupling}). The endpoints of the 8 candidates of a scene lie within 1.8\,m of each other, and an unsafe candidate is typically only 0.3\,m from the safe candidate that the evaluator selects; nevertheless, the evaluator assigns the lowest drivable-area probabilities to the candidates that leave the road (Fig.~\ref{fig:futures}).
It relies on the imagined future: 39\% of its attention is on the future-frame tokens, and its sensitivity to the future concentrates on the regions that define each metric, the road boundary for DAC and the lead vehicle for NC and TTC (Fig.~\ref{fig:saliency}).

\begin{table}[t]
  \centering
  \caption{\textbf{Tie threshold $\delta$ on NAVSIM \cmtt{navtest}}: PDMS of the single trajectory after 1k, 3k and 5k updates, with $\eta=0.1$ and $\beta=300$.}
  \label{tab:tie}
  \small
  \setlength{\tabcolsep}{6pt}
  \begin{tabular}{cccc}
    \toprule
    $\delta$ & 1k & 3k & 5k \\
    \midrule
    -- & 89.8 & 89.9 & 90.0 \\
    0.02 & \textbf{90.3} & \textbf{90.4} & \textbf{90.4} \\
    \bottomrule
  \end{tabular}
\vspace{-10pt}
\end{table}

\begin{table}[t]
  \centering
    \caption{\textbf{Consensus advantage on NAVSIM \cmtt{navtest}}: best-of-8 PDMS, with the evaluator trained alongside in both settings.}
  \label{tab:consensus}
  \small
  \setlength{\tabcolsep}{5pt}
  \begin{tabular}{lcccc}
    \toprule
    Advantage & 1k & 2k & 3k & 4k \\
    \midrule
    Base value only & 91.93 & 92.20 & \textbf{91.94} & 92.13 \\
    Consensus & \textbf{91.95} & \textbf{92.22} & \textbf{91.94} & \textbf{92.17} \\
    \bottomrule
  \end{tabular}
\end{table}

\noindent\textbf{Consensus Advantage.}
The tie threshold $\delta$ adds 0.4--0.5 PDMS at every checkpoint (Tab.~\ref{tab:tie}). The pre-trained evaluator is optimistic about the policy's own candidates: in round~0, its selection is worse than the single trajectory (90.7 vs.\ 91.0, Tab.~\ref{tab:ladder}), and as the sole reward in online RL it is exploited, with PDMS falling from 90.3 to 88.1 while it keeps
predicting NC $=1.000$ (App.~\ref{app:results}). We therefore combine it with the base value: in the joint rounds, the evaluator is trained online on the same candidates that it evaluates and can only withdraw reinforcement (Eq.~\eqref{eq:consensus}). Since the consensus couples the policy's reinforcement with the evaluator's assessment, its effect appears in selection: compared with the base value alone, it matches or improves best-of-8 at every checkpoint (Tab.~\ref{tab:consensus}).

\begin{table}[t]
  \centering
    \caption{\textbf{Post-training the simulator on NAVSIM \cmtt{navtest}}. Top: after 2k updates. Bottom: with the policy fixed, at the start and at the best of 2k updates.}
  \label{tab:roles}
  \small
  \setlength{\tabcolsep}{4pt}
  \begin{tabular}{lcc}
    \toprule
    & \multicolumn{2}{c}{Simulator} \\
    \cmidrule(lr){2-3}
    & Fixed & Post-trained \\
    \midrule
    Joint round 2 (single) & \textbf{91.88} & 91.58 \\
SimScale round (best-of-8) & \textbf{92.13} & 92.07 \\
    \bottomrule
  \end{tabular}
\end{table}

\noindent\textbf{Model Optimization.}
Keeping the simulator fixed performs best (Tab.~\ref{tab:roles}). The evaluator relies on the imagined futures, yet the futures of nearby candidates differ only slightly, so post-training the simulator mainly enlarges the evaluator's lag behind the policy, as it adds the divergence of its futures to Eq.~\eqref{eq:lag} and changes the latents that the policy attends to.

\section{Conclusion}
\label{sec:conclusion}
We presented \textbf{\ours{}}, a recursive self-improvement framework for end-to-end autonomous driving that unifies the policy, simulator, and evaluator within a single world action model. Through failure mining and joint post-training, \ours{} iteratively improves the policy and evaluator while adapting training scene selection and exploration. Experiments demonstrate state-of-the-art performance across four evaluation settings on NAVSIM \cmtt{navtest} (v1, v2), \cmtt{navhard} (v2), and HUGSIM, with further gains from scaling training data using synthetic scenes from SimScale. These highlight the potential of world model imagination not only for action generation, but also for guiding the continuous improvement of driving policies and their evaluator.


{
    \small
    \bibliographystyle{ieeenat_fullname}
    \bibliography{main}
}

\clearpage
\maketitlesupplementary
\appendix

\section{Related Work}
\label{sec:related}

\noindent\textbf{World action models in end-to-end autonomous driving.}
Driving world models add foresight to imitation-trained
planners~\cite{transfuser,uniad,vad,diffusiondrive}, as action-conditioned video
simulators~\cite{drivewm,epona,xworld} or as latent predictors that shape the planner's
representation~\cite{law,drivefuture,drivejepa,latentwam}. World action models
generate actions together with future observations~\cite{vpp,uva,motus,fastwam}; in
driving, the imagined future serves as an imitation target dropped at
inference~\cite{metis,universe,simwam} or as a condition for the
action~\cite{driveva,drivewam,drivelaw}, possibly with depth, semantics or geometric
constraints~\cite{eponav2,drivedreamerpolicy,physwam}. In all of them, imagination serves action generation. \ours{} makes the evaluator a third role of the WAM, so that imagination also serves to evaluate and improve the model's own actions.

\noindent\textbf{Learned evaluators in end-to-end autonomous driving.}
Planners are often improved by selection: candidates from a vocabulary or a generative
model~\cite{diffusiondrive,goalflow} are ranked by a scorer trained to predict rule-based
sub-scores~\cite{hydramdp,gtrs,drivesuprim,sparsedrivev2,drivor}, possibly using futures
predicted by a BEV world model~\cite{wote}. Such a scorer is trained once, either independently or on a shared scene encoder, on human or imitation-generated candidates. Learned critics in RL tend
to be optimistic and are corrected with synthesized failures~\cite{adr1}. In \ours{}, the
evaluator is a role of the WAM itself: it attends to each candidate's imagined future through joint attention in every layer and is continually trained on the current policy's candidates.

\noindent\textbf{Reinforcement learning in end-to-end autonomous driving.}
Policy-gradient RL~\cite{ppo,grpo} and its extensions to diffusion and flow
models~\cite{ddpo,flowgrpo,diffusionnft} refine diffusion planners~\cite{diffusiondrivev2},
vision--language--action planners~\cite{amtp,sgdrive,wamflow} and WAMs~\cite{simwam,eponav2}
with rule-based rewards, or interact with reconstructed environments~\cite{rad,worldengine} and
generative world models~\cite{roxdrive,adr1}. The training scenes are usually chosen by a
fixed rule, for example the low-scoring ones~\cite{simwam}, in the spirit of hard-example
mining and curriculum learning~\cite{ohem,curriculum,plr}. In \ours{}, by contrast, the model's own evaluator assesses the candidates jointly with the measured driving metrics, and the training scenes are selected from the policy's current failures.

\noindent\textbf{Recursive self-improvement in autonomous driving.}
Recursive self-improvement requires a system to improve the process by which it improves~\cite{rsisurvey}, and recent work brings it to physical
agents~\cite{physicalrsi,whoimprovesrobot}. Driving policies have gone beyond human
demonstrations through large-scale self-play~\cite{selfplaydrive} and RL in interactive
worlds~\cite{drivezero}, with manually constructed simulators and hand-designed rewards. \ours{}
obtains the consequences of a plan from its own imagination and, every round, re-selects its failure sets, widens its exploration and refines its evaluator. Concurrent work applies a recursive
world action loop to urban navigation~\cite{riwanav}; to our knowledge, \ours{} is the first
recursive self-improvement framework for world action models in autonomous driving.

\section{Model and Pre-training Details}
\label{app:model}

\noindent\textbf{Model.}
$O_t$ and $O_\tau$ are processed by the simulator's weights, $A$ by the policy's and $V$ by the
evaluator's. Each of the 30 blocks applies AdaLN conditioned on the noise level, a masked
joint self-attention, cross-attention layers that attend to the ego state and the navigation command, and an FFN; in the joint self-attention, each role projects its tokens with its own
query, key and value weights into one shared attention space of 24 heads of 128 dimensions. The navigation command is encoded
by UMT5~\cite{umt5} and the ego state (speed, acceleration and the past four poses) by an
MLP. The simulator's weights (7.18B parameters) start from a Wan2.2-TI2V-5B~\cite{wan}
model fine-tuned on NAVSIM~\cite{drivewam}; the policy's (1.76B) and the evaluator's (0.82B)
weights are initialized from them; with the shared condition encoders (0.14B), the model
has 9.9B parameters in total. Each of their 30 blocks starts from the
corresponding block of the simulator: parameters of the same shape are copied and the
others are linearly interpolated along the mismatched dimensions, with a rescaling that
preserves the output scale; only the trajectory embeddings and the six score heads are
initialized anew.

\noindent\textbf{Flow matching.}
Actions and future video are both modeled with flow matching~\cite{flowmatching}. For a
clean sample $x_0$,
\begin{equation}
  x_\sigma=(1-\sigma)\,x_0+\sigma\,\epsilon,\qquad \epsilon\sim\mathcal N(0,I),
\end{equation}
\begin{equation}
  \mathcal L_{\mathrm{FM}}=\mathbb E_{\sigma,\epsilon}\Big[w(\sigma)\,
  \big\|v_\theta(x_\sigma,\sigma)-(\epsilon-x_0)\big\|^2\Big].
\end{equation}
Generation integrates from $\sigma=1$ to $0$ with Euler steps
$x_{k+1}=x_k+\Delta_k\,v_\theta(x_k,\sigma_k)$, $\Delta_k=\sigma_{k+1}-\sigma_k<0$, using
10 steps for actions and 5 for video.

\noindent\textbf{Training modes.}
The model is trained in three modes, world action model (WAM), action-conditioned world model (AC-WM) and value model (VM), with the losses
\begin{gather}
  \mathcal L_{\mathrm{WAM}}=\mathcal L_{A}+\mathcal L_{O},\qquad
  \mathcal L_{\mathrm{AC\text{-}WM}}=\mathcal L_{O}, \nonumber\\
  \mathcal L_{\mathrm{VM}}=\textstyle\sum_{m\in\mathcal M}\mathrm{BCE}\big(p_m,\,y_m\big),
\end{gather}
where $\mathcal L_A$ and $\mathcal L_O$ are the flow-matching losses of the action and the
future, $p_m=\mathrm{sigmoid}(\ell_m)$ are the evaluator's probabilities and $y_m$ the corresponding
driving metrics.

\noindent\textbf{Value of a candidate.}
For best-of-$N$ selection and the probe, the six probabilities are combined into the value of a
candidate,
\begin{equation}
  U(A,\hat O)=p_{\mathrm{NC}}\,p_{\mathrm{DAC}}\,
  \frac{5\,p_{\mathrm{TTC}}+5\,p_{\mathrm{EP}}+2\,p_{\mathrm C}}{12}.
  \label{eq:utility}
\end{equation}

\noindent\textbf{Pre-training.}
Pre-training runs on navtrain with a global batch of 128, AdamW
($(\beta_1,\beta_2)=(0.9,0.95)$, weight decay 0.1) and learning rates of $5\times10^{-6}$ for the
simulator, $5\times10^{-5}$ for the policy and the evaluator and $10^{-4}$ for new layers,
with 500 warm-up steps and the rate halved at step 15k. In the first stage (16k steps),
the WAM, AC-WM and VM modes are mixed at
85\%\,/\,10\%\,/\,5\%, and the evaluator takes ground-truth trajectories and futures as input, half of them noised; this stage reaches 90.08 PDMS on navtest. In the second stage (2k steps), the
mix is 25\%\,/\,15\%\,/\,60\%, and the evaluator takes the model's own actions and imagined futures as input, with labels computed online; the resulting model reaches 90.28 PDMS on navtest and
serves as the initialization of all post-training.

\noindent\textbf{Inference cost.}
On one A100 GPU with batch size 1 and bfloat16 precision, the model takes 0.65\,s per plan with
the single trajectory, which generates only the action, and 1.9\,s with best-of-8, which also
imagines the future of each of the 8 candidates and evaluates them. Since the 8 candidates are
processed as one batch, the latency of best-of-8 grows by a factor of 2.9 rather than 8.

\section{Post-training Details}
\label{app:train}

\noindent\textbf{SDE sampler, reward and objectives.}
Of the 10 denoising steps, the first 3 are deterministic Euler steps and the last $K_s=7$
($\sigma\le0.7$) are the SDE steps of Flow-GRPO~\cite{flowgrpo},
\begin{equation}
  x_{k+1}=\mu_\theta(x_k)+s_k\,\xi_k,\qquad \xi_k\sim\mathcal N(0,I),
\end{equation}
\begin{equation}
  \mu_\theta(x_k)=x_k+\Delta_k\Big[v_\theta+\frac{g_k^2}{2\sigma_k}\big(x_k+(1-\sigma_k)\,v_\theta\big)\Big],
\end{equation}
with $s_k=g_k\sqrt{-\Delta_k}$ and $g_k=\eta\sqrt{\sigma_k/(1-\sigma_k)}$. The training reward
aggregates the six driving metrics $m$ with ego-progress weight $w=10$,
\begin{equation}
  r(m)=m_{\mathrm{NC}}\,m_{\mathrm{DAC}}\,\frac{w\,m_{\mathrm{EP}}+5\,m_{\mathrm{TTC}}+2\,m_{\mathrm C}}{7+w};
\end{equation}
only NC and DAC are multiplicative, so a TTC failure does not zero the reward, and a group can still distinguish a candidate with high ego progress but insufficient headway to the lead vehicle from a shorter but safe one. The policy
minimizes the clipped objective with an anchor,
\begin{multline}
  \mathcal L_{\mathrm I}(\theta)=
  -\frac{1}{|\mathcal G|K_s}\sum_{i\in\mathcal G}\sum_{k}
  \min\!\Big(\rho_{i,k}\tilde A_i,\\
  \mathrm{clip}(\rho_{i,k},1{-}\epsilon,1{+}\epsilon)\,\tilde A_i\Big)\\
  +\beta\,\frac{1}{NK_s}\sum_{i,k}\frac{\big\|\mu_\theta(x_{i,k})-\mu_{\mathrm{ref}}(x_{i,k})\big\|^2}{3H},
  \label{eq:objective}
\end{multline}
where $\mathcal G$ are the candidates of untied groups, $\rho_{i,k}=\pi_\theta/\pi_{\mathrm{old}}$
is the likelihood ratio of the $k$-th transition, $H=8$ is the number of waypoints, and
$\mu_{\mathrm{ref}}$ is the policy at the start of the round.

\noindent\textbf{Optimization.}
The policy's LoRA has rank 16 and $\alpha=32$ on all attention projections of the policy's weights (31.5M parameters) and is trained with AdamW ($(\beta_1,\beta_2)=(0.9,0.95)$, weight decay 0.01) at a learning rate of $5\times10^{-5}$, with a linear warm-up over 100 updates and no gradient clipping. Each update takes 8 scenes with their $N=8$ candidates; the clip range is $\epsilon=0.005$, and advantages are clipped to $\pm5$. The evaluator is trained at a learning rate of $5\times10^{-6}$--$10^{-5}$, and its offline refreshes use $10^{-5}$ for 5k updates. A round typically runs 2k--5k updates. All training runs on 8 GPUs with 80\,GB of memory each; pre-training takes about 32 hours and each post-training round about half a day to a day.

\noindent\textbf{Evaluator lag.}
The policy reuses each rollout for $K$ updates, corrected by the likelihood ratio, so the evaluator evaluates candidates of the current policy $\theta$, whose distribution differs from that of the earlier policy $\theta'$ on whose candidates it was trained.
Eq.~\eqref{eq:lag} combines Pinsker's inequality, $|\mathbb E_\nu e-\mathbb E_{\nu'}e|\le
\mathrm{TV}(\nu,\nu')\le\sqrt{\mathrm{KL}(\nu\|\nu')/2}$ for $e\in[0,1]$, with the chain rule of the
KL divergence over the sampling chain. A trained simulator would further add the divergence of its
futures given the candidate, which is why the joint rounds keep it fixed (Sec.~\ref{sec:exp_ablation}). Each SDE step is
Gaussian with variance $s_k^2$, so
\begin{equation*}
  \mathrm{KL}(\nu_\theta\|\nu_{\theta'})\le\mathrm{KL}_0+\textstyle\sum_k
  \mathbb E\,\|\mu_\theta(x_k)-\mu_{\theta'}(x_k)\|^2/(2s_k^2),
\end{equation*}
with the expectation over the chain of $\theta$ and $\mathrm{KL}_0$ the divergence of the
states entering the SDE steps, which the deterministic steps produce; $\kappa_0=2\,\mathrm{KL}_0$. The evaluator's expected error can thus change by at most the drift of the SDE means, measured in units of the injected noise. The anchor limits this drift within a round, and each round's probe provides the evaluator with candidates of the current policy.

\noindent\textbf{Rounds.}
Post-training runs round~0, rounds 1--2, two joint rounds and the SimScale round; the
policy's LoRA is merged at the end of each round. Round~0 selects the scenes in which the logged human trajectory is better than the
policy by more than 0.1 PDMS. Exploration grows from $\eta=0.3$ in rounds 0--2 to 0.5 in the joint rounds and 0.7 in
the SimScale round, with $\beta\eta=30$. In round~1,
the evaluator is refreshed offline with the policy frozen, on candidates sampled with $\eta=0.5$ so that the candidates contain enough failures; half of the scenes are
drawn at random from all training scenes, a quarter have at least one unsafe candidate, and a
quarter are safe but have a deterministic output below 0.9 PDMS. The SimScale round probes the SimScale scenes in the same way,
mixes their failure sets one to one with the second joint round's training scenes (Tab.~\ref{tab:routing}), and trains the
policy and the evaluator as in the joint rounds. For the simulator post-training in Tab.~\ref{tab:roles}, a LoRA of rank 16
on the simulator is trained with $\mathcal L_{\mathrm{AC\text{-}WM}}$ at every update; within a joint
round, it is trained on $\mathcal N^{\mathrm{sim}}$ jointly with the policy and the evaluator.

\begin{table}[!htb]
  \centering
  \caption{\textbf{Training scenes of the second joint round}. Cand.~0 denotes the deterministic output, and selection the candidate selected by the evaluator.}
  \label{tab:routing}
  \footnotesize
  \setlength{\tabcolsep}{3pt}
  \begin{tabular}{@{}p{0.80\columnwidth}r@{}}
    \toprule
    Scenes & Share \\
    \midrule
    Selection below cand.~0 by more than 0.02, or an unsafe selection with a safe cand.~0 & 10\% \\
    Other selections below cand.~0 ($\mathcal N_r^{\mathrm{eval}}$) & 35\% \\
    Mixed groups of the policy ($\mathcal N_r^{\mathrm{pol}}$) & 35\% \\
    Other scenes, drawn at random & 20\% \\
    \bottomrule
  \end{tabular}
\end{table}

\noindent\textbf{Effect of the mixture ratios.}
Only untied groups contribute to the policy gradient. Let
$g(s)$ be the gradient of the clipped term of Eq.~\eqref{eq:objective} on scene $s$, $w_k$
the share of group $k$, $\rho_k$ the fraction of its scenes that are untied, and $\bar g_k$
the mean of $g$ over them:
\begin{equation}
  \mathbb E_s\big[g(s)\big]=\textstyle\sum_k w_k\,\rho_k\,\bar g_k.
  \label{eq:mix}
\end{equation}
The mixture ratios thus determine each source's contribution to the policy update. Random scenes rarely have
mixed candidates (2.7--8.5\% on navtrain, Tab.~\ref{tab:eta}), whereas the policy's mixed groups start
untied and become tied as the policy learns them (App.~\ref{app:stats}), which is why every
round probes again.

\noindent\textbf{Exploration strength and anchor weight.}
Our actions are per-step increments normalized per dimension and our flow schedule has no
shift, so the SDE settings of Flow-GRPO~\cite{flowgrpo} do not transfer
directly, and we weight the anchor uniformly over $(x,y,\psi)$, as SimWAM's per-axis
weights~\cite{simwam} are tuned for its own action parameterization and flow shift. The setting $\beta=300$ at $\eta=0.1$ (Tab.~\ref{tab:beta}) corresponds to $\beta\eta=30$ (Sec.~\ref{sec:rsi}), which gives $\beta=100$ at
$\eta=0.3$ in round~0 and $\beta=60$ at $\eta=0.5$ in the joint rounds; $\beta$ is not tuned further.

\noindent\textbf{Tie threshold.}
Groups whose candidates differ only in EP have a reward standard deviation of about
0.006--0.012. A TTC failure lowers a candidate's reward by $\tfrac{5}{17}$, the weight of TTC in $r$, so one such failure among eight candidates gives a standard deviation of
$\tfrac{5}{17}\cdot\tfrac{\sqrt7}{8}\approx0.097$; $\delta=0.02$ separates the two cases.

\section{Statistics of the Loop}
\label{app:stats}

\noindent\textbf{Failure sets.}
Round~0 selects the 1,865 scenes in which the logged human trajectory clearly outperforms the policy; 94\% of them are safety failures. The policy learns its failure set within a round, as the share of tied groups rises from 20\% to 48\% in round~2, and leaves fewer failures across rounds: its failure set shrinks from 5,034 scenes in round~2 to 2,815 in joint round~1, and the training scenes in which its
deterministic output is unsafe fall from 1,747 for the pre-trained policy to 478 after round~0
and 292 before the joint rounds.

\noindent\textbf{Low-score scenes.}
Of the 19,369 training scenes in which the pre-trained policy scores below 0.9 PDMS, only
9\% (1,747) are safety failures, and in 80\% of these low-score scenes the pre-trained policy already scores higher than the logged human trajectory. On navtest, the low-score scenes with safety failures make up 28.7\% of all low-score scenes
but account for 97\% of the policy's gap to the human trajectory.

\section{Further Analysis of the Evaluator}
\label{app:vis}

\noindent\textbf{Attention and saliency.}
We analyze a model from joint round~1 on 64 navtrain scenes from its failure set, re-scoring the single trajectory and
the 8 candidates of each scene with their saved imagined futures. The value tokens attend to the imagined future throughout the network: 39\% of their attention is on the future-frame tokens, rising to 45--56\% in blocks 14--19. Their sensitivity to the imagined
future differs by metric (Fig.~\ref{fig:saliency}): over all scenes, the Grad$\times$Input
maps of NC and TTC, both of which concern other agents, are similar (spatial correlation
0.82), whereas that of DAC, which concerns the road boundary, differs from both (0.46 and
0.40).

\section{External-Coupling Baseline}
\label{app:baseline}

\begin{figure*}[t]
  \centering
  \includegraphics[width=\textwidth]{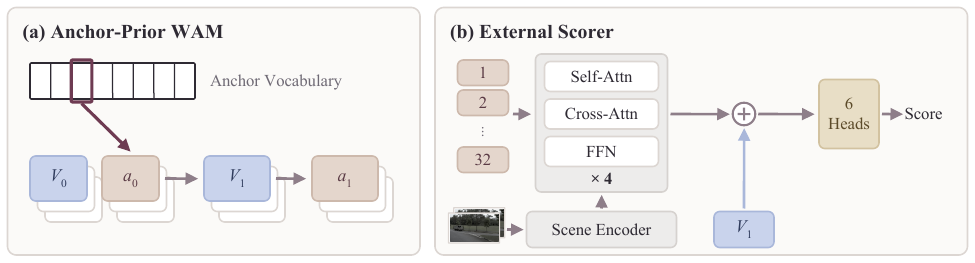}
  \caption{Architecture of the external-coupling baseline (Tab.~\ref{tab:coupling}). (a)~The generator: a
  WAM with anchor priors. (b)~The external scorer, which adds features of the imagined future $V_1$ to its candidate tokens.}
  \label{fig:baseline}
\end{figure*}

\noindent\textbf{Generator.}
We build a WAM generator with anchor priors (Fig.~\ref{fig:baseline}a). A vocabulary of 32 trajectories, each of 8 poses $(x,y,\psi)$ at 2\,Hz, is obtained by
$k$-means. During training, the anchor $a$ closest to the logged
trajectory is written, without noise, into the first action slot $a_0$, where it conditions
the generation, and the flow of the predicted action $a_1$ starts from
$(a+r\epsilon)/\sqrt{1+r^2}$ with $r=0.0886$ instead of pure noise. At test time, each anchor
yields one candidate and its imagined future (the stacked boxes in Fig.~\ref{fig:baseline}a),
32 per scene.

\noindent\textbf{Scorer.}
The external scorer (Fig.~\ref{fig:baseline}b) follows the design of DrivoR~\cite{drivor} and has its own scene encoder, a
DINOv2~\cite{dinov2} ViT-S/14 with registers and LoRA~\cite{lora}, which turns four camera images
into 64 scene tokens. Each of the 32 candidates is embedded into one token; four decoder
layers apply self-attention among the candidates, cross-attention to the scene tokens and an
FFN, and six heads predict the sub-scores, which are aggregated as in Eq.~\eqref{eq:utility} to select a candidate. To give the scorer access to the consequences that the WAM imagines, a two-layer reader attends from each
candidate token to the WAM's last-block keys and values of that candidate's imagined future
and adds the result to the token, gated per sub-score, before the six heads. The WAM is frozen, and the scorer is
trained on its candidates with their driving metrics as labels, using binary
cross-entropy, a pairwise ranking loss on EP and an expected-regret loss on the selection.

\begin{table}[!htb]
  \centering
  \caption{\textbf{Candidate selection on NAVSIM \cmtt{navtest}}. Single, Select and Oracle denote the PDMS of the single trajectory, the selected candidate and the best candidate. $^\dagger$~Hydra-MDP scores the same 8,192 trajectories in every scene, nearly as many as the 12,146 navtest scenes; its oracle is not reported, and we estimate it to be close to 100. $^\ast$~denotes the external-coupling baseline of Fig.~\ref{fig:baseline}.}
  \label{tab:coupling}
  \small
  \setlength{\tabcolsep}{3.5pt}
  \begin{tabular}{lcccc}
    \toprule
    Method & \#Cand. & Single & Select & Oracle \\
    \midrule
    Hydra-MDP$^\dagger$~\cite{hydramdp} & 8,192 & -- & 91.0 & $\approx$100 \\
    Anchor-prior WAM + scorer$^\ast$ & 32 & 90.1 & 90.1 & 98.2 \\
    \ours{} & 8 & 92.1 & 92.2 & 94.1 \\
    \bottomrule
  \end{tabular}
\end{table}

\section{Additional Results}
\label{app:results}

\subsection{Ablation of the Loop Design}
\label{sec:exp_loop}

A naive application of Flow-GRPO, with SDE on the last 3 steps, $\eta=0.2$, independent initial noise,
$\beta=25$ and low-score scenes, lowers PDMS from 90.3 to 83.7. Its training reward rises from 0.746 to
0.859, but because EP rises from 0.62 to 0.84 while TTC falls from 1.00 to 0.89: group standardization
amplifies negligible differences between near-identical candidates, so the policy drives 2--3\,m further
in 4\,s, and its TTC failure rate on navtest rises from 5.0\% to about 18--21\%. Shared initial noise,
uniform anchor weights over $(x,y,\psi)$, a stronger anchor (Tab.~\ref{tab:beta}) and the tie threshold
(Tab.~\ref{tab:tie}) suppress this trend, and the round-0 setting reaches 91.0 PDMS with a TTC failure rate
of 4.3\%, driving 0.14\,m less than the pre-trained model in 4\,s. A larger $\eta$ is needed as well: with
$\eta=0.1$, 94\% of the groups are tied, whereas with $\eta=0.3$ and the failure set only 10\% are tied at
the start of round~0.

\subsection{Choice of Post-Trained Roles}
\label{sec:exp_roles}

For the bottom row of Tab.~\ref{tab:roles}, the simulator's LoRA acts only on the imagined
future frames; since the policy's input is unchanged, the policy is kept fixed, and the evaluator is trained alongside on the new futures (App.~\ref{app:train}). Retrained
alone, with the policy fixed, on the evaluator failure set and as many random scenes, the
evaluator ranks the candidates more accurately (pairwise accuracy from 64\% to 81\%) but ranks safe
candidates above unsafe ones less often (from 72\% to 68\%), and its selection no longer outperforms the single trajectory (Tab.~\ref{tab:evaluator}).

\subsection{Pre-Trained Evaluator as the Sole Reward}

With the pre-trained evaluator as the sole reward, PDMS falls from 90.3 to 88.1, while the evaluator's own predictions improve: it keeps predicting NC $=1.000$ and raises its predicted EP from 0.898 to 0.903, whereas the true NC falls from 0.984 to 0.976 and the true EP from 0.852 to 0.847. The policy drives further (from 19.9\,m to 20.8\,m in 4\,s), and the collision rate rises from 1.6\% to 2.5\% and the off-road rate from 2.1\% to 3.9\%.

\section{HUGSIM Evaluation Details}
\label{app:hugsim}

\noindent\textbf{Protocol.}
The prechallenge345 set contains 345 scenarios built on 82 scenes from KITTI-360, nuScenes,
PandaSet and Waymo: 49 easy, 126 medium, 86 hard and 84 extreme scenarios. Easy scenarios contain
no inserted actor; every medium scenario contains one actor that is stopped or moves along a fixed
path; nearly half of the hard and almost all extreme scenarios contain an actor that repeatedly
re-plans toward the ego vehicle. Following DrivoR~\cite{drivor}, we use the
\textit{before\_fixes} version of the benchmark and the ground-truth navigation commands. An
episode ends upon a collision, when the ego vehicle deviates more than 10\,m from the route, when
the route is completed, or after 100\,s; the HD-Score multiplies the mean step score
$\mathrm{NC}\cdot\mathrm{DAC}\cdot(5\,\mathrm{TTC}+2\,\mathrm{C})/7$ by the route completion.

\noindent\textbf{Interface.}
Every 0.25\,s, HUGSIM renders the camera images, which we resize to the NAVSIM resolution;
the model receives them together with the ego state and the navigation command, and outputs a
4\,s trajectory, which HUGSIM's controller tracks until the next step. As on NAVSIM, we use the
single trajectory ($N{=}1$) without video generation.

\noindent\textbf{Results per dataset.}
Tab.~\ref{tab:hugsim_datasets} reports the HD-Score per source dataset and difficulty level.
\ours{}-Scale improves over \ours{} on every dataset.

\begin{table}[!htb]
  \centering
  \caption{\textbf{HUGSIM HD-Score per source dataset and difficulty level}.}
  \label{tab:hugsim_datasets}
  \footnotesize
  \setlength{\tabcolsep}{3pt}
  \begin{tabular}{llccccc}
    \toprule
    Method & Dataset & Easy & Med. & Hard & Extr. & All \\
    \midrule
    \ours{} & KITTI-360 (79) & 61.5 & 39.4 & 5.6 & 0.6 & 25.1 \\
     & nuScenes (87) & 91.4 & 61.6 & 41.5 & 22.3 & 50.9 \\
     & PandaSet (51) & 87.8 & 66.7 & 5.3 & 7.7 & 37.4 \\
     & Waymo (128) & 90.3 & 53.1 & 20.8 & 7.2 & 39.6 \\
     & All (345) & 82.0 & 54.6 & 19.1 & 10.1 & 38.8 \\
    \midrule
    \ours{}-Scale & KITTI-360 (79) & 71.9 & 55.4 & 6.0 & 0.5 & 32.2 \\
     & nuScenes (87) & 91.5 & 67.3 & 57.6 & 18.3 & 55.5 \\
     & PandaSet (51) & 91.2 & 71.6 & 4.6 & 7.6 & 39.3 \\
     & Waymo (128) & 95.8 & 69.5 & 26.4 & 8.5 & 48.4 \\
     & All (345) & 87.3 & 66.4 & 24.8 & 9.4 & 45.1 \\
    \bottomrule
  \end{tabular}
\end{table}



\end{document}